\documentclass[runningheads]{llncs}
\usepackage[T1]{fontenc}
\usepackage{graphicx}
\usepackage{hyperref}
\usepackage{mathtools}
\usepackage{amsmath}
\usepackage{amsfonts}
\usepackage{makecell}
\usepackage{multirow}
\usepackage{marvosym} 
\usepackage{calc}

\begin{document}
\title{Hyperbolic Embedding Layers for Language Modeling}
%
%
\author{Daniela Noemi Rim\inst{1}\textsuperscript{(\Letter)}\orcidID{0000-0002-4527-8028} \and
Heeyoul Choi\inst{2}}
\authorrunning{D. N. Rim and H. Choi}
%
\institute{Facultad de Ingeniería, \\
Universidad de Palermo, Buenos Aires, Argentina\\
\email{danielarim@handong.ac.kr} \and 
Dept. of Artificial Intelligence, Computer and Electrical Engineering, \\
Handong Global University, Pohang, Republic of Korea}
\maketitle              
\begin{abstract}
Recent advances in large-scale deep learning models have improved significantly the performance of language modeling in natural language processing. However, most of these models rely on Euclidean representations at the embedding level, which ignore geometric relationships between token embeddings such as hierarchy and semantic or structural similarity. This work proposes incorporating a modular hyperbolic embedding layer that learns representations in this curved space via Riemannian optimization. The outputs are subsequently projected to Euclidean space, making the model compatible with standard Transformer backbones for language modeling tasks. Our trained models with hyperbolic embeddings consistently outperform their Euclidean counterparts in quantitative scores (perplexity, predictive entropy) and qualitative downstream tasks (probing tasks and conceptual entailment evaluations). 

\keywords{hyperbolic embedding  \and language model \and hierarchy.}
\end{abstract}
\section{Introduction}

The recent developments of Large Language Models (LLMs) in terms of scalability of model parameters and training data have significantly improved the performance of language modeling tasks in natural language processing (NLP). However, these improvements often come at the expense of efficiency \cite{treviso2023efficient,bender2021dangers} and interpretability, and scale alone does not directly address the question of how language should be represented \cite{shen-etal-2021-explicitly}.
Current language models in NLP usually assume that word and sentence embeddings are learned in Euclidean space \cite{nickel2017poincare}. While this assumption is mathematically convenient and facilitates optimization, it fails to efficiently model the rich hierarchical, relational, and structured properties in language  \cite{nickel2017poincare}.

Nickel and Kiela \cite{nickel2017poincare} introduced \textit{Poincaré Embeddings}: embedding symbolic structures such as knowledge graphs and taxonomies into the Poincaré ball via Riemannian optimization. Using this method, WordNet ($\sim82k$ concepts) could be represented in low dimensions with far less distortion than Euclidean embeddings. On the other hand, end-to-end hyperbolic neural networks (HNNs) were introduced to generalize perceptrons and recurrent networks to constant-curvature manifolds, \cite{ganea2018hyperbolic}. This resulted in a family of curvature-aware models, including hyperbolic attention networks \cite{gulcehre2018han}, hyperbolic graph neural networks \cite{zhang2021hgan}, graph convolutional networks in hyperbolic space \cite{chami2019hgcnn}, hyperbolic variational autoencoders \cite{mathieu2019continuous}, and the more recent architecture Hyperbolic Transformer \cite{yang2024hypformer}. Concurrent with our work, several efforts have explored hyperbolic geometry for language models, including hierarchy-aware transformer encoders \cite{he2024hits}, mixture-of-curvature hyperbolic LLMs \cite{he2025helm}, hyperbolic state-space models \cite{patil2025him}, and efficient hyperbolic linear attention \cite{li2025hyliformer}.

Previous work has demonstrated that hyperbolic embeddings offer advantages in representing taxonomies and entailment graphs; however, their application has been largely limited to tasks with explicit tree-like supervision or to fully hyperbolic neural networks trained in an end-to-end fashion. The latter are often computationally demanding, difficult to optimize, and not easily integrated with standard architectures. There remains a gap in leveraging curvature-aware representations in general-purpose language models, where hierarchical structure is implicit rather than predefined.

In this work, we present a hyperbolic embedding layer as a modular component within Euclidean Transformer-based architectures, taking advantage of the space curvature for hierarchical and relational structures while preserving architectural compatibility and end-to-end differentiability. The idea is to embed tokens in the Poincaré ball, project them to Euclidean space, and forward them through the Reformer (or nanoGPT) models. We test our proposed model across well-known language modeling corpora (PTB, WikiText-2, Text8, Wiki-103), entailment datasets, and probing tasks, which resulted in a performance increase while reducing the number of parameters.
We also present evaluations on predictive performance and confidence (Entropy-Based Model Confidence) and semantic structure preservation in conceptual relations (Conceptual Entailment Evaluation).

\section{Background}

Formally, an $n$-dimensional hyperbolic space $\mathbb{H}^n$ is the unique (up to isometry) complete, simply connected Riemannian manifold with $K=-c$. Practical implementations of this space require a coordinate system (model) in which distances, gradients, and transformations can be computed efficiently. In this work, we use the Poincaré ball model, which provides a conformal representation of the hyperbolic space within the open Euclidean ball $\mathbb{B}_c^n=\{x\in\mathbb{R}^n:\ \|x\|<1/\sqrt{c}\}$.
This model can capture feature representations of fine-grained semantic similarities while embedding global hierarchies compactly within the bounded ball \cite{nickel2017poincare}.

The Riemannian metric of the Poincaré Ball rescales the Euclidean distances to the geodesic distance
\begin{equation}
d_{\mathbb{B}_c}(u,v)=\operatorname{arcosh}\!\left(1+\frac{2c\,\|u-v\|^2}{(1-c\|u\|^2)(1-c\|v\|^2)}\right).
\label{eq:poincare_dist}
\end{equation}
As $\|u\|\to 1/\sqrt{c}$, $d_{\mathbb{B}_c}(u,v)\to\infty$, points near the boundary of the ball are exponentially farther apart. 
These geometric properties make the Poincaré model well aligned with language representations that must simultaneously express local similarity and global hierarchy. We fix $c=1$, following prior work \cite{nickel2017poincare,ganea2018hyperbolic}.

Hyperbolic spaces require exponential and logarithmic maps to compute gradient updates or linear transformations (more naturally performed in Euclidean vector spaces) \cite{dumitru2025preeminence}. Formally, for a point $\mathbf{x} \in \mathbb{B}_c^n$, the tangent space $T_{\mathbf{x}}\mathbb{B}_c^n$ is a Euclidean space that linearly approximates the manifold in a small neighborhood around $\mathbf{x}$. The exponential map ($\exp_{\mathbf{x}} : T_{\mathbf{x}}\mathbb{B}_c^n \to \mathbb{B}_c^n$) projects a tangent vector back onto the manifold along the geodesic emanating from $\mathbf{x}$, while the logarithmic map ($\log_{\mathbf{x}} : \mathbb{B}_c^n \to T_{\mathbf{x}}\mathbb{B}_c^n$) performs the inverse operation.

\section{Method}

This modular embedding layer exploits the expressive capacity of hyperbolic geometry at the representation level, while retaining the scalability of Euclidean Transformer backbones such as Reformer \cite{kitaev2020reformer} and GPT-like models \cite{radford2019language}.
Each token $x_i, i \in \{1, \dots, V\}$, where $V$ is the vocabulary size, is associated with a learnable embedding vector $\mathbf{e}^h_i \in \mathbb{B}^n_c$, where each embedding is initialized with small random values such that $\|\mathbf{e}^h_i\| \ll 1$, to ensure they remain inside the unit ball.

To enable the integration of Transformer-based models with the bottom layer hyperbolic embeddings, we project points from the manifold to its tangent space at the origin ($\mathbf{0}$) using the logarithmic map:
\begin{equation*}
\phi_{\mathbb{B}\to\mathbb{R}}(\mathbf{e}^h_i)
= \log_{\mathbf{0}}^c(\mathbf{e}^h_i)
= \frac{\tanh^{-1}(\sqrt{c}\|\mathbf{e}^h_i\|)}{\sqrt{c}\|\mathbf{e}^h_i\|}\,\mathbf{e}^h_i.    
\end{equation*}
This mapping produces $\mathbf{z}_i = \phi_{\mathbb{B}\to\mathbb{R}}(\mathbf{e}^h_i) \in T_{\mathbf{0}}\mathbb{B}^d_c \simeq \mathbb{R}^d$, providing a locally isometric Euclidean representation that captures the manifold’s geometry around the origin. The transformation is differentiable and invertible within the ball.

The tangent-space embeddings are then linearly transformed to match the dimensionality $d'$ of the Transformer model:
\begin{equation*}
    \mathbf{e}_i = \mathbf{W}\mathbf{z}_i + \mathbf{b},
\qquad
\mathbf{W} \in \mathbb{R}^{d'\times d},\ \mathbf{b} \in \mathbb{R}^{d'}.
\end{equation*}
The standard sinusoidal positional encoding $\mathrm{PE}_i \in \mathbb{R}^{d'}$ is added like $\tilde{\mathbf{e}}_i = \mathbf{e}_i + \mathrm{PE}_i$, resulting in Euclidean representations that encode both semantic and sequential information. The positional encoding remains Euclidean because it represents linear temporal order rather than hierarchical structure.

In practice, our hybrid model uses the standard Adam optimizer for its Euclidean layers, while the hyperbolic parameters are optimized with Riemannian Adam \cite{becigneul2018riemannian}. Intuitively, the exponential map takes the current point $\mathbf{w}_t$ and moves it along the geodesic in the direction of the negative Riemannian gradient, ensuring the update $\mathbf{w}_{t+1}$ remains on the manifold. This process allowed us to use end-to-end backpropagation during training with parameter updates that respect the underlying hyperbolic geometry.

\begin{figure*}[]
  \centering
  \includegraphics[width=1.0\linewidth]{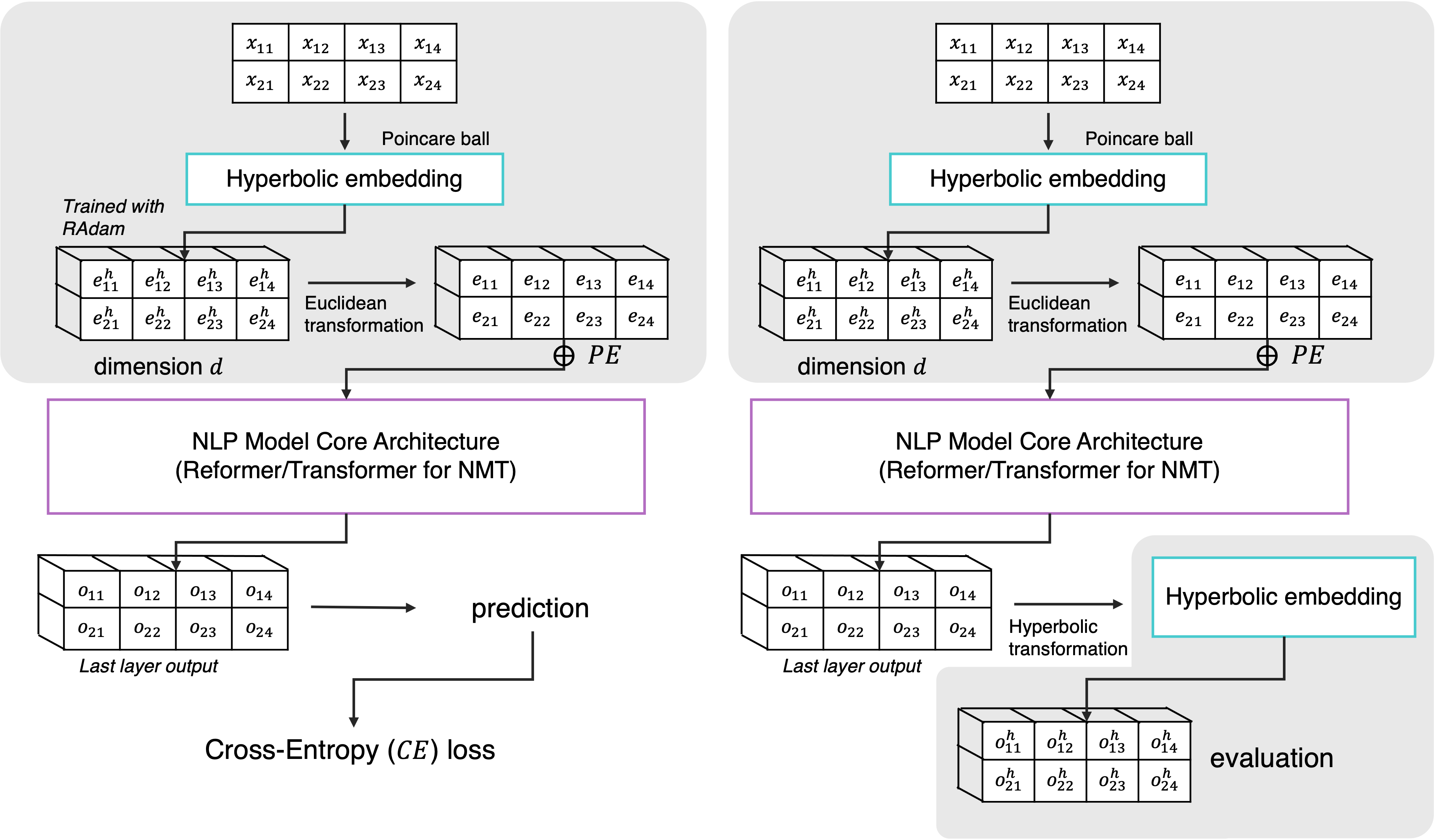}
\caption[Hyperbolic Transformer/Reformer Architecture]{Schematic of the proposed hyperbolic embedding architecture during \textit{training} (left) and \textit{inference} (right). The shaded box shows our modular layer.
  Tokens are first mapped into hyperbolic space via Poincaré embeddings and projected to the tangent (Euclidean) space using $\log_{\mathbf{x}}$ before being processed by the Transformer/Reformer core. During inference or evaluation, the resulting representations can be re-embedded into hyperbolic space via $\exp_{\mathbf{x}}$ to analyze hierarchical or geometric structure. 
  Prediction and loss computation remain in Euclidean space.}
\label{fig:hyp_arch}
\end{figure*}

During evaluation of curvature-regularized loss or distance-based similarity (when embeddings or gradients need to be mapped back to the manifold), we use the exponential map:
\begin{equation}
    \hat{\mathbf{e}^h}_i = \exp_{\mathbf{0}}^c(\mathbf{e}_i),
    \label{eq:exp_pract}
\end{equation}
ensuring that all representations remain on the hyperbolic manifold and that their geometric relationships are preserved. This mapping is applied to $\mathbf{e}_i$ prior to the addition of positional information\footnote{Since $\mathrm{PE}_i$ encodes sequence-relative position rather than token-level semantic or hierarchical content, including it would distort the type-level distances used in our geometric analyses (entailment and $\delta$-thinness evaluations, Section 4).}. 
The resulting Euclidean embeddings $\tilde{\mathbf{e}}_i$ are processed by a Transformer-based backbone. In this work, we primarily use the Reformer model \cite{kitaev2020reformer}, which retains the expressivity of Transformers while improving computational and memory efficiency. 
The whole architecture is illustrated in Figure \ref{fig:hyp_arch}. 

\section{Experiments}

For the language modeling experiments, we employed four standard benchmarks: PTB \cite{marcinkiewicz1994building}, WikiText-2, Text8, and Wiki103 (adapted from \cite{ma2019tensorized}) (Table \ref{tab:dataset_stats}). All datasets are processed following the conventions established in prior work on Transformer-based architectures.

\begin{table}[htbp]
\centering
\caption[Language Modeling Datasets]{Language modeling's datasets statistics: number of training tokens, testing tokens, and vocabulary size.} 
\begin{tabular}{|l|c|c|c|}
\hline
\textbf{Dataset}
& \textbf{Training Tokens}
& \textbf{Testing Tokens} 
& \textbf{Voc. Size} \\
\hline
\textbf{PTB}   & 887,521    & 78,669     & 10,000 \\
\textbf{WikiText-2} & 2,051,910  & 241,211    & 33,000 \\
\textbf{Text8} & 15,301,749 & 1,703,459  & 254,000 \\
\textbf{WikiText-103} & 101,425,671 & 241,211  & 267,000 \\
\hline
\end{tabular}
\label{tab:dataset_stats}
\end{table}

To evaluate the quality of the embeddings in terms of semantic meanings, we curated 250 word pairs spanning five relation types from the Wiki-103 dataset: hierarchical, associative, part–of, temporal/sequential, and causal. The pairs were partly generated by a large language model (LLM) \footnote{ChatGPT $4o$- consulted in May 2025} and manually verified to ensure soundness and quality. 
We also evaluated the hyperbolic embedding trained models using probing tasks related to semantic understanding from the SentEval library: Tree depth (TreeDepth), Top constituents (TopConst), Verb tense (Tense), Subject number (SubjNum), Object number (ObjNum). These tasks measure the extent to which sentence encoders retain syntactic and semantic information  \cite{conneau2018senteval,conneau2018you}.

Each corpus is tokenized using the vocabulary builder described in \cite{ma2019tensorized}, which counts token occurrences and constructs an indexed dictionary including special symbols (\texttt{<pad>}, \texttt{<unk>}, and \texttt{<eos>}). Sentences are concatenated into continuous token streams and split into fixed-length segments for training. 

For sequential training, sequence lengths follow \cite{ma2019tensorized}: 35 for PTB, and 256 for WikiText-2, Text8, and Wiki103. Each batch is arranged as a strictly ordered tensor of shape $[T, B]$, where $T$ is the truncated backpropagation length and $B$ the batch size. For each segment, a shifted version of the same tensor is used as target to predict the next token.
A comprehensive hyperparameter search was performed across batch sizes, learning rates ($10^{-2}$–$10^{-6}$) and embedding dimensions ($32$–$512$) for both Euclidean baselines and hyperbolic variants. The model perplexity (PPL) is computed as $2^{CE_{Loss}}$, and intermediate embeddings are periodically stored for quality of embedding evaluations (entailment, probing, and geometric analyses). The transformer-based models are implemented in PyTorch, monitored with  Weights \& Biases (wandb) \url{https://wandb.ai/home}, and trained on NVIDIA 1080 Ti / TITAN Xp GPUs.  

Our primary baseline is the Reformer architecture \cite{kitaev2020reformer}, configured with six layers, eight attention heads and a hidden dimensionality of 512.  We also extend experiments to nanoGPT (a well-known reproduction of the model GPT-2 \cite{radford2019language}) in the later Section \ref{sec:nanogpt}. Pytorch libraries such as \textit{geoopt} allow us to compute the logarithmic and exponential maps automatically.

\subsection{Results and Discussion}

\subsubsection{Language Modeling}

Table \ref{tab:hyperb_results} shows the test perplexity (PPL) results. On PTB, the baseline and hyperbolic models are matched in parameter count ($13.1$M) and embedding size ($512$). Despite identical capacity, the hyperbolic model achieves a lower perplexity ($25.67$ vs. $27.31$), indicating more efficient language modeling.
On WikiText-2, we observe a favorable trade-off between model size and performance; the hyperbolic model achieves a substantially lower 35.08 PPL with only 28.6M parameters while the baseline achieves 38.03 PPL with 37M parameters. 

Our results show that the performance of hyperbolic embeddings is higher on larger corpora. On Text8, the hyperbolic model achieves $69.85$ PPL with only 198M parameters and 256-$d$ embeddings, whereas the baseline with 263M parameters and 512-$d$ embeddings yields $73.79$ PPL. On Wiki103, the hyperbolic model results in 38.86 PPL with 209M parameters (256-$d$ embeddings), outperforming the baseline’s 50.27 PPL with 277M parameters. 

\begin{table}[htbp]
\caption[PPL for Language Modeling]{Test perplexity of Reformer with (H.) and without (B.) hyperbolic embeddings across datasets. The best results are in bold.}
\centering
\begin{tabular}{|l|c|c|c|c|}
\hline
\textbf{Dataset}
& \textbf{Mode}
& \textbf{Parameters}
& \textbf{Embed Size} 
& \textbf{Test PPL} \\
\hline
\textbf{PTB } & \textbf{B.} & $\sim$13,1 M  & 512 & 27.31 \\
            & \textbf{H.} & $\sim$13,1 M  & 512 & \textbf{25.67} \\
\hline
\textbf{WikiText-2}  & \textbf{B.} & $\sim$37,0 M  & 512 & 38.03 \\
            & \textbf{H.} & $\sim$28,6 M  & 256 & \textbf{35.08} \\
\hline
\textbf{Text8 }  & \textbf{B.} & $\sim$263,1 M & 512 & 73.787 \\
            & \textbf{H.} & $\sim$198,8 M & 256 & \textbf{69.847} \\
\hline
\textbf{Wiki103}  & \textbf{B.} & $\sim$277,3 M & 512 & 50.27 \\
            & \textbf{H.} & $\sim$209,4 M & 256 & \textbf{38.863} \\
\hline
\end{tabular}
 \label{tab:hyperb_results}
\end{table}

\subsubsection{Entropy and Confidence Analysis}

To ensure that our model's significant drop in perplexity score (Table \ref{tab:hyperb_results}) is paired with a higher confidence in the sequence predictions, we compute the entropy of the predicted distributions. For each test sample, we get the Shannon entropy of the Softmax distribution and average it across the whole test datasets. 

As shown in Table \ref{tab:hyp_entr}, our hyperbolic models achieve lower entropy than their Euclidean counterparts. The improvement is again more evident on the larger datasets (Wiki103, Text8), which we attribute to the linguistic complexity increase with dataset size, where the geometric structure of hyperbolic embeddings encourages more stable predictions. 

\begin{table}[htbp]
    \caption{Average predictive entropy across test datasets.}
    \centering
    \begin{tabular}{|c|c|c|}
    \hline
    \textbf{Dataset} & \textbf{Euclidean} & \textbf{Hyperboli}c \\
    \hline
    \textbf{PTB} & 4.0055 & 3.9630 \\
    \textbf{Wiki-2} & 4.6171 & 4.5750 \\
    \textbf{Text8} & 5.7945 & 5.6074 \\
    \textbf{Wiki103} & 5.5893 & 5.0791 \\
    \hline
    \end{tabular}
    \label{tab:hyp_entr}
\end{table}

\subsubsection{Entailment analysis}

\begin{figure}[ht!]
\centering
\includegraphics[width=0.95\textwidth]{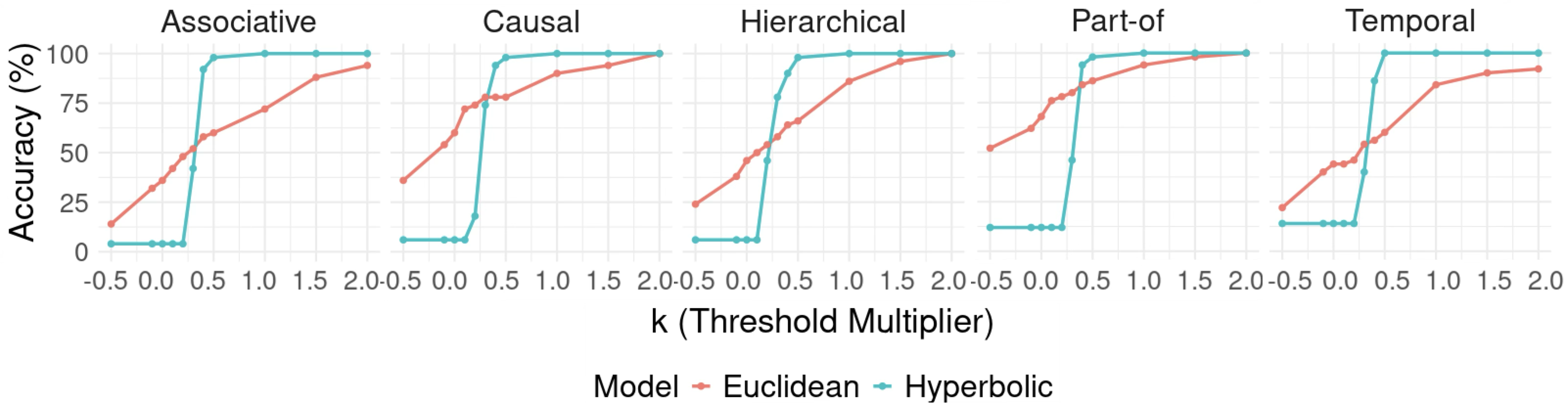}
\caption[Hyperbolic Embeddings for Semantic Entailment Evaluation]{Accuracy for entailment evaluation across semantic categories as a function of threshold multiplier $k$.}
\label{fig:entailm}
\end{figure}

To test the quality of the learned hyperbolic embeddings, we use the entailment pairs distilled from the Wiki103 dataset. For each semantic relation type, we compute pairwise distances $d_{\mathcal{H}}$ (hyperbolic) and $d_{\mathcal{E}}$ (Euclidean), and classify a pair as ``entailed/related” when its distance falls below $\mu + k\sigma$ (dataset-specific mean $\mu$ and std $\sigma$; whit a variating $k$). The resulting accuracy vs.\ $k$ are shown in Fig. \ref{fig:entailm}. 

Our results show a clustering difference between learned Euclidean and hyperbolic embeddings. In the hyperbolic space, the accuracy of entailed pairs remains low at very strict thresholds ($k=0.0$–$0.1$), but sharply increases at a certain $k$, with most categories reaching $>90\%$ accuracy by $k=0.4$. This suggests that true entailments are tightly clustered in this space, separated more cleanly from unrelated pairs. In contrast, the learned Euclidean embeddings exhibit a slower accuracy increase, requiring much larger thresholds to approach comparable accuracy. This suggests that Euclidean spaces distribute learned related and unrelated pairs more diffusely.

\subsubsection{Probing tasks}

To further test the quality of the linguistic properties captured by our hyperbolic embedding layer, we evaluated the Reformer model on a set of probing tasks from SentEval. 

As shown in Table \ref{tab:probing_results_dev_test}, our hyperbolic model consistently outperforms the Euclidean baseline across all probing tasks, with gains from $+0.22$ to $+4.52$ points. The largest improvements are observed in \textbf{SubjNumber} and \textbf{ObjNumber} predictions, tasks that require the model to retain agreement across long spans. The result reinforces the hypothesis that hyperbolic geometry encodes hierarchical and dependent-like semantic structures better. Improvements in \textbf{Tense} prediction and \textbf{TopConstituents} classification also suggest that hyperbolic embeddings preserve both sequential and structural cues more effectively than Euclidean embeddings.

\begin{table*}[ht!]
\caption[Probing task results for baseline and hyperbolic models]{Probing task results for baseline and hyperbolic models on development and test sets. Numbers in parentheses show absolute improvement over baseline.}
\centering
\begin{tabular}{|l|c|c|c|c|}
\hline
\multirow{2}{*}{} & \multicolumn{2}{c}{\textbf{Baseline}} & \multicolumn{2}{c|}{\textbf{Hyperbolic}} \\
\cline{2-5}
 & \textbf{Dev} & \textbf{Test} & \textbf{Dev} & \textbf{Test} \\
\hline
\textbf{Depth} & 31.95 & 31.75 & 32.17 (+0.22) & 32.23 (+0.48) \\
\textbf{TopConst.} & 71.33 & 71.03 & 73.13 (+1.80) & 73.02 (+1.99) \\
\textbf{SubjNumber} & 71.03 & 70.15 & 75.11 (+4.08) & 73.47 (+3.32) \\
\textbf{ObjNumber} & 64.84 & 65.90 & 69.36 (+4.52) & 70.10 (+4.20) \\
\textbf{Tense} & 66.83 & 62.24 & 70.19 (+3.36) & 65.50 (+3.26) \\
\hline
\textbf{Average} & 61.196 & 60.214 & 63.992 (+2.79) & 62.864 (+2.65) \\
\hline
\end{tabular}
\label{tab:probing_results_dev_test}
\end{table*}

\subsubsection{Hyperbolicity via \texorpdfstring{$\delta-$}thinness}

\begin{figure*}[ht]
\centering
\includegraphics[width=0.37\textwidth]{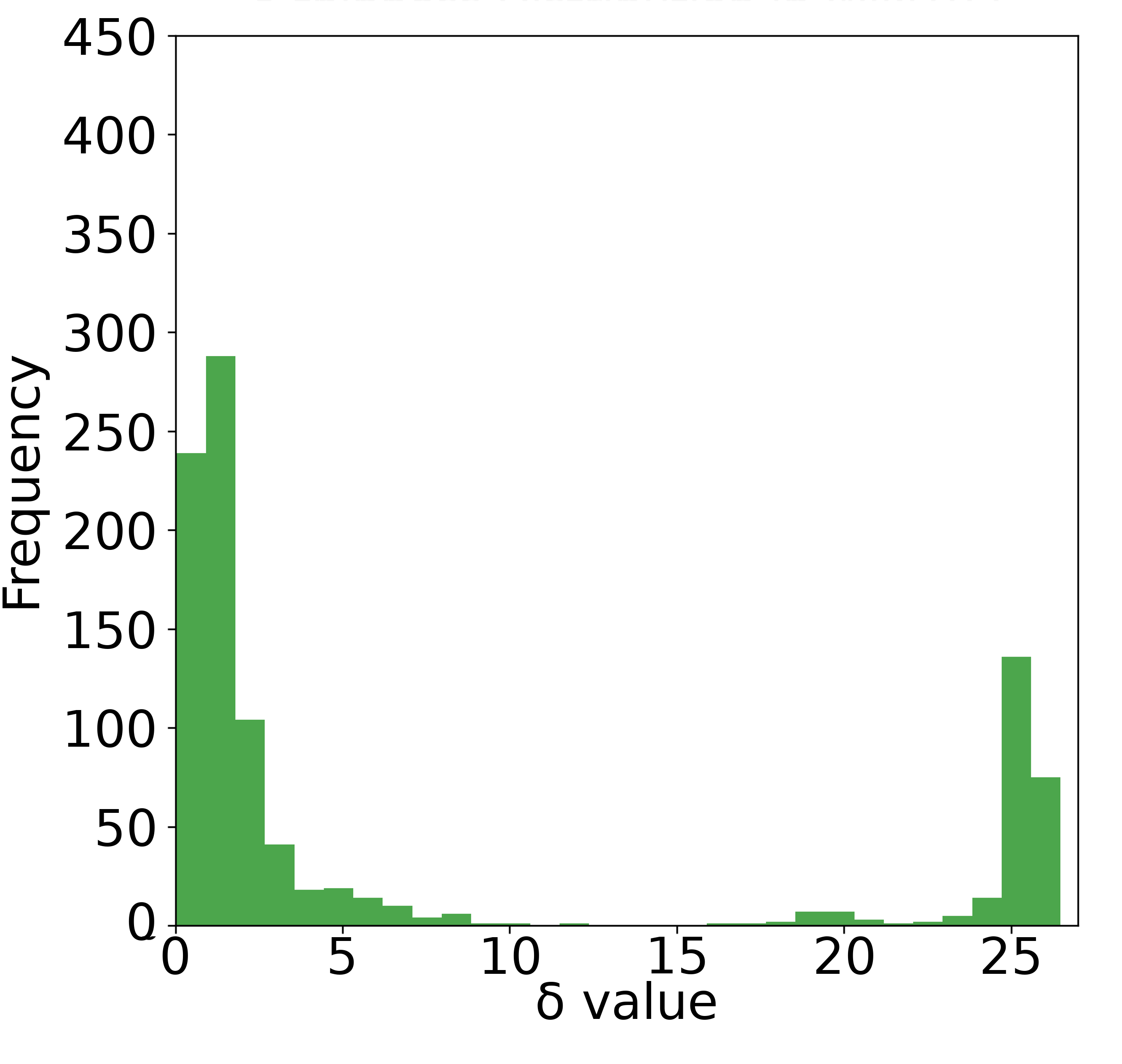}
\hspace{0.25in}
\includegraphics[width=0.37\textwidth]{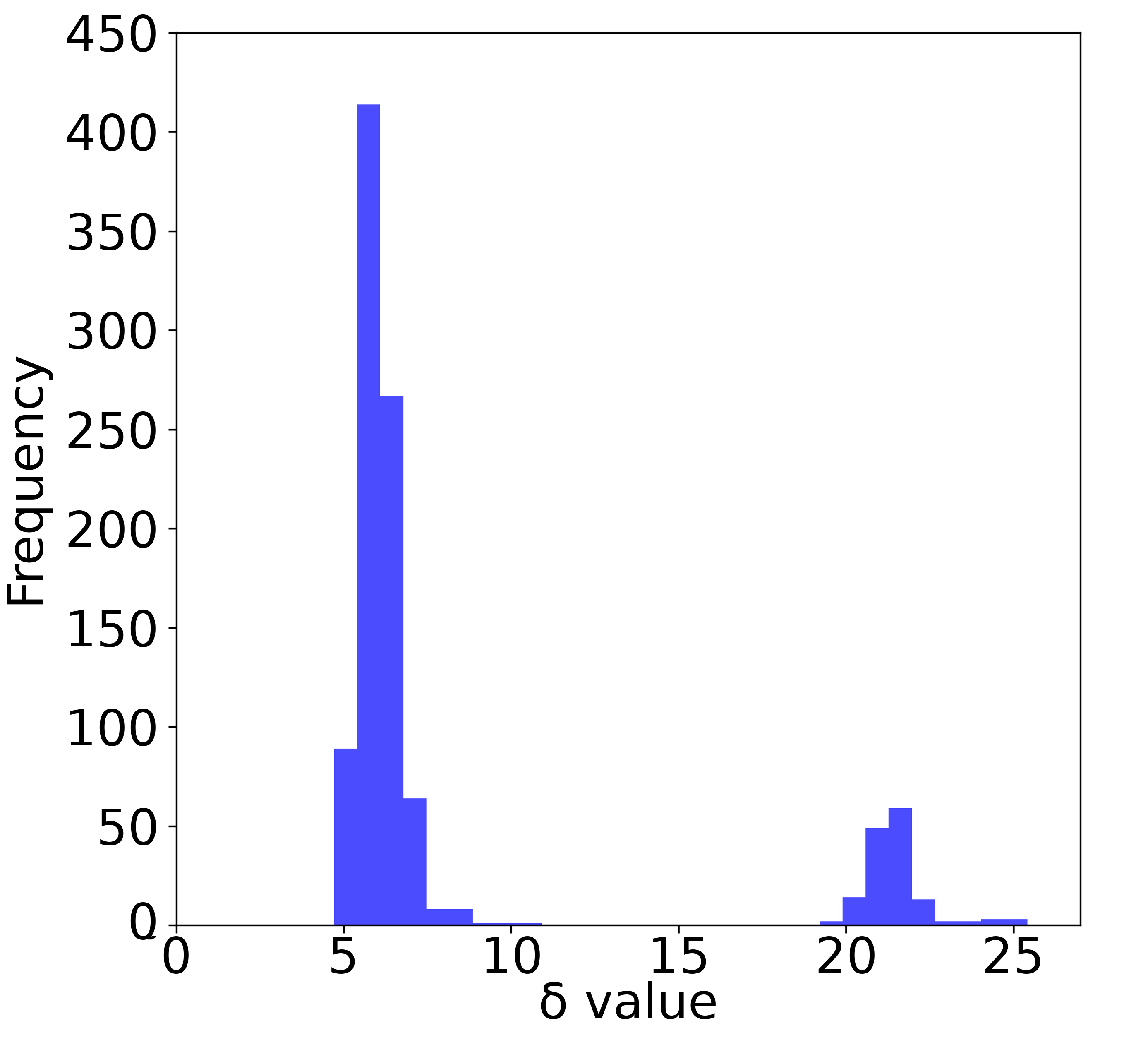}
\caption[Distribution of $\delta$-thinness values]{Distribution of $\delta$-thinness values for Wiki103 (right) and PTB (left).}
\label{fig:delta_dist}
\end{figure*}

In order to check that the hyperbolic embedding layer was indeed learning a space which conformed to hyperbolic geometry, we measured the average $\delta$-thinness \cite{gilbert2024hyperbolicity} random words in the learned space. We compared our largest LM dataset Wiki103, with the PTB dataset, the smallest one. A space is considered more hyperbolic if the geodesic triangles formed between these samples show low $\delta$ values.
As shown in Figure \ref{fig:delta_dist}, both learned datasets exhibit hyperbolicity for 1,000 randomly sampled $\delta$ triangles (majority clustering with mean values closer to zero.)

We show in Table \ref{tab:delta_results} the $\delta-$triangle statistics. Wiki103 has lower mean values of $\delta$ than PTB, with their distribution being narrower around such value. The resulting trained embeddings of PTB showing less hyperbolicity is in correlation with the simplicity of the dataset, which is an expected outcome.

\begin{table}[t!]
\centering
\caption[Comparison of $\delta$-thinness between Wiki103 and PTB]{Comparison of $\delta$-thinness between Wiki103 and PTB. Lower values indicate a stronger hyperbolic structure.} 
\begin{tabular}{|l|c|c|}
\hline
\textbf{Metric} & \textbf{Wiki103 (Large)} & \textbf{PTB (Small)} \\
\hline
\textbf{Mean} $\delta$   & 7.2592 & 8.5119 \\
\textbf{Median} $\delta$ & 1.6752 & 6.0592 \\
\textbf{Max} $\delta$    & 26.3257 & 24.9118 \\
\textbf{Min} $\delta$    & 0.0198 & 4.6939 \\
\hline
\end{tabular}
\label{tab:delta_results}
\end{table}

\subsection{Scalability: nanoGPT} \label{sec:nanogpt}

To evaluate transfer beyond Reformer, we integrated the hyperbolic embedding layer into a GPT-2 small model, {\it nanoGPT} ($\sim$124M parameters\footnote{\url{https://github.com/karpathy/nanoGPT}}) trained on the OpenWebText corpus \cite{Gokaslan2019OpenWeb}. This dataset consists of 38GB of Reddit-linked text, preprocessed into 50,257 tokens. 

We show the validation perplexity results in Table \ref{tab:gpt_loss}. Our hyperbolic model achieves a slightly lower perplexity than the baseline ($21.04$ vs.\ $21.13$), despite the identical architecture and parameter count \footnote{The Riemannian optimizer's hyperparameters were retuned specifically for this setup rather than reused from the Reformer experiments, to account for the larger model scale and different architecture.}. While the absolute gain is modest, we want to highlight that hyperbolic embeddings can be integrated into large decoder-only architectures, providing consistent improvements without additional overhead.

\begin{table}[t]
\caption[Validation Loss and Perplexity Comparison]{Validation loss and PPL comparison of nanoGPT in the language modeling task trained using OpenWebText data.}
\centering
\begin{tabular}{|l|c|c|}
\hline
\textbf{} & \textbf{Baseline} & \textbf{Hyper. best} \\
\hline
\textbf{Val. loss} & 3.051   & 3.04651 \\
\textbf{PPL }      & 21.1365 & 21.0419 \\
\hline
\end{tabular}
\label{tab:gpt_loss}
\end{table}

As in the Reformer case, we tested the quality of the embeddings with SentEval tasks (Table \ref{tab:probing_tasks}). The results are similar in behavior to the Reformer model: the hyperbolic variants provide small but consistent improvements across most syntactic tasks. For example, object number and tense prediction improve by $+0.8$ and $+0.6$ points, respectively. TopConstituent classification remains nearly identical in accuracy, while subject numbers' are marginally lower. These results indicate that hyperbolic embeddings transfer to larger decoder-only architectures, though the Reformer showed more consistent gains throughout the tasks.

\begin{table}[t]
\caption[Probing task results for baseline and hyperbolic models for nanoGPT]{SentEval probing task accuracy for nanoGPT baseline and hyperbolic models.}
\centering
\begin{tabular}{|l|c|c|}
\hline
\textbf{Task} & 
\textbf{Euclidean} & 
\textbf{Hyp. (lr $1e^{-4}$)}\\
\hline
\textbf{Depth}           & 36.36\%  & \textbf{36.6\%}   \\
\textbf{TopConst.} & \textbf{78.79\%} & 78.78\%    \\
\textbf{SubjNumber}      & \textbf{86.7\%}  & 85.37\%  \\
\textbf{ObjNumber}       & 83.03\%  & \textbf{83.84\%}   \\
\textbf{Tense }          & 84.98\%  & \textbf{85.59\%}   \\
\hline
\textbf{Average }        & 73.97\%  & \textbf{74.04\%}  \\
\hline
\end{tabular}
\label{tab:probing_tasks}
\end{table}

\section{Conclusion}

We introduced a hyperbolic modular embedding layer in Transformer-based architectures to benefit from the geometry of the space. Our empirical results in the language modeling tasks show a reduction of test perplexity relative to Euclidean baselines at comparable or smaller parameter counts. Furthermore, the predictive entropy consistently decreases in our model, indicating sharper distributions which, combined with the improvements in perplexity, suggest better-calibrated confidence. The dual improvement in both entropy and perplexity supports the hypothesis that hyperbolic spaces provide a more compact representation to ease learning the underlying distribution. In terms of embedding quality, we demonstrated how our hyperbolic embeddings enhance SentEval probing tasks and outperform Euclidean distances in an unsupervised conceptual entailment task, with significant improvements in accuracy at tighter thresholds and higher AUC. Furthermore, we showed a nanoGPT application on OpenWebText that shows a relative improvement, which, even though smaller than the Reformer's, indicates that the benefits of hyperbolic embeddings are still present as model capacity and data scale increase.
Overall, our empirical results show there are quantitative and qualitative advantages in using hyperbolic embeddings for language modeling. Future work should explore the adequate adaptation to larger pre-trained Language Models.

\begin{credits}
\subsubsection{\ackname}
This work was supported by the MSIT(Ministry of Science, ICT), Korea, under the Global Research Support Program in the Digital Field program (RS-2024-00431394) supervised by the IITP(Institute for Information \& Communications Technology Planning \& Evaluation).

\subsubsection{\discintname}
The authors have no competing interests to declare that are relevant to the content of this article.
\end{credits}

%
%
%
\bibliographystyle{splncs04}
\bibliography{mybibliography}

@article{treviso2023efficient,
  title={Efficient methods for natural language processing: A survey},
  author={Treviso, Marcos and Lee, Ji-Ung and Ji, Tianchu and Aken, Betty van and Cao, Qingqing and Ciosici, Manuel R and Hassid, Michael and Heafield, Kenneth and Hooker, Sara and Raffel, Colin and others},
  journal={Transactions of the Association for Computational Linguistics},
  volume={11},
  pages={826--860},
  year={2023},
  publisher={MIT Press}
}

@inproceedings{bender2021dangers,
  title={On the dangers of stochastic parrots: Can language models be too big?},
  author={Bender, Emily M and Gebru, Timnit and McMillan-Major, Angelina and Shmitchell, Shmargaret},
  booktitle={ACM conference on fairness, accountability, and transparency},
  pages={610--623},
  year={2021}
}

@article{kitaev2020reformer,
  title={Reformer: The efficient transformer},
  author={Kitaev, Nikita and Kaiser, {\L}ukasz and Levskaya, Anselm},
  journal={arXiv preprint arXiv:2001.04451},
  year={2020}
}

@article{conneau2018senteval,
  title={Senteval: An evaluation toolkit for universal sentence representations},
  author={Conneau, Alexis and Kiela, Douwe},
  journal={arXiv preprint arXiv:1803.05449},
  year={2018}
}

@article{becigneul2018riemannian,
  title={Riemannian adaptive optimization methods},
  author={B{\'e}cigneul, Gary and Ganea, Octavian-Eugen},
  journal={arXiv preprint arXiv:1810.00760},
  year={2018}
}

@article{ma2019tensorized,
  title={A tensorized transformer for language modeling},
  author={Ma, Xindian and Zhang, Peng and Zhang, Shuai and Duan, Nan and Hou, Yuexian and Zhou, Ming and Song, Dawei},
  journal={Advances in Neural Information Processing Systems},
  volume={32},
  pages={2232--2242},
  year={2019}
}

@misc{Gokaslan2019OpenWeb,  
	title={OpenWebText Corpus},
	author={Aaron Gokaslan and Vanya Cohen},
	howpublished={\url{http://Skylion007.github.io/OpenWebTextCorpus}}, 
	year={2019}
}

@article{gilbert2024hyperbolicity,
  title={Hyperbolicity, slimness, and minsize, on average},
  author={Gilbert, Anna C and Yim, Joon-Hyeok},
  journal={arXiv preprint arXiv:2412.05746},
  year={2024}
}

@article{dumitru2025preeminence,
  title={On the Preeminence of Euclidean Geometry: Nash’s Embedding Theorems},
  author={Dumitru, Mircea and Ornea, Liviu},
  journal={Journal for General Philosophy of Science},
  volume={56},
  number={1},
  pages={47--57},
  year={2025},
  publisher={Springer}
}

@article{conneau2018you,
  title={What you can cram into a single vector: Probing sentence embeddings for linguistic properties},
  author={Conneau, Alexis and Kruszewski, German and Lample, Guillaume and Barrault, Lo{\"\i}c and Baroni, Marco},
  journal={arXiv preprint arXiv:1805.01070},
  year={2018}
}

@inproceedings{shen-etal-2021-explicitly,
  title={Explicitly modeling syntax in language models with incremental parsing and a dynamic oracle},
  author={Shen, Yikang and Tan, Shawn and Sordoni, Alessandro and Reddy, Siva and Courville, Aaron},
  booktitle={Proceedings of the 2021 Conference of the North American Chapter of the Association for Computational Linguistics: Human Language Technologies},
  pages={1660--1672},
  year={2021}
}

@article{ganea2018hyperbolic,
  title={Hyperbolic neural networks},
  author={Ganea, Octavian and B{\'e}cigneul, Gary and Hofmann, Thomas},
  journal={Advances in neural information processing systems},
  volume={31},
  year={2018}
}

@article{nickel2017poincare,
  title={Poincar{\'e} embeddings for learning hierarchical representations},
  author={Nickel, Maximillian and Kiela, Douwe},
  journal={Advances in neural information processing systems},
  volume={30},
  year={2017}
}

@article{gulcehre2018han,
  title={Hyperbolic attention networks},
  author={Gulcehre, Caglar and Denil, Misha and Malinowski, Mateusz and Razavi, Ali and Pascanu, Razvan and Hermann, Karl Moritz and Battaglia, Peter and Bapst, Victor and Raposo, David and Santoro, Adam and others},
  journal={arXiv preprint arXiv:1805.09786},
  year={2018}
}

@article{zhang2021hgan,
  title={Hyperbolic graph attention network},
  author={Zhang, Yiding and Wang, Xiao and Shi, Chuan and Jiang, Xunqiang and Ye, Yanfang},
  journal={IEEE Transactions on Big Data},
  volume={8},
  number={6},
  pages={1690--1701},
  year={2021},
  publisher={IEEE}
}

@article{chami2019hgcnn,
  title={Hyperbolic graph convolutional neural networks},
  author={Chami, Ines and Ying, Zhitao and R{\'e}, Christopher and Leskovec, Jure},
  journal={Advances in neural information processing systems},
  volume={32},
  year={2019}
}

@article{mathieu2019continuous,
  title={Continuous hierarchical representations with poincar{\'e} variational auto-encoders},
  author={Mathieu, Emile and Le Lan, Charline and Maddison, Chris J and Tomioka, Ryota and Teh, Yee Whye},
  journal={Advances in neural information processing systems},
  volume={32},
  year={2019}
}

@inproceedings{yang2024hypformer,
  title={Hypformer: Exploring efficient transformer fully in hyperbolic space},
  author={Yang, Menglin and Verma, Harshit and Zhang, Delvin Ce and Liu, Jiahong and King, Irwin and Ying, Rex},
  booktitle={ACM SIGKDD Conference on Knowledge Discovery and Data Mining},
  pages={3770--3781},
  year={2024}
}

@article{marcinkiewicz1994building,
  title={Building a large annotated corpus of English: The Penn Treebank},
  author={Marcinkiewicz, Mary Ann},
  journal={Using Large Corpora},
  volume={273},
  pages={31},
  year={1994},
  publisher={MIT Press Cambridge, MA, USA}
}

@article{radford2019language,
  author = {Radford, Alec and Wu, Jeffrey and Child, Rewon and Luan, David and Amodei, Dario and Sutskever, Ilya},
  title = {Language Models are Unsupervised Multitask Learners},
  journal = {OpenAI Blog},
  year = {2019}
}

@article{he2024hits,
  title={Language Models as Hierarchy Encoders},
  author={He, Yuan and Yuan, Zhangdie and Chen, Jiaoyan and Horrocks, Ian},
  journal={arXiv preprint arXiv:2401.11374},
  year={2024}
}

@article{li2025hyliformer,
  title={HyLiFormer: Hyperbolic Linear Attention for Skeleton-based Human Action Recognition},
  author={Li, Yue and Qu, Haoxuan and Liu, Mengyuan and Liu, Jun and Cai, Yujun},
  journal={arXiv preprint arXiv:2502.05869},
  year={2025}
}

@article{patil2025him,
  title={Hierarchical Mamba Meets Hyperbolic Geometry: A New Paradigm for Structured Language Embeddings},
  author={Patil, Sarang and Pandey, Ashish Parmanand and Koutis, Ioannis and Xu, Mengjia},
  journal={arXiv preprint arXiv:2505.18973},
  year={2025}
}

@inproceedings{he2025helm,
  title={{HELM}: Hyperbolic Large Language Models via Mixture-of-Curvature Experts},
  author={He, Neil and Anand, Rishabh and Madhu, Hiren and Maatouk, Ali and Krishnaswamy, Smita and Tassiulas, Leandros and Yang, Menglin and Ying, Rex},
  booktitle={Advances in Neural Information Processing Systems},
  volume={38},
  year={2025}
}

\end{document}